\documentclass[11pt,a4paper]{article}
\usepackage{iftex}
\usepackage[T1]{fontenc}
\ifPDFTeX
\usepackage[utf8]{inputenc}
\fi
\usepackage{lmodern}
\usepackage[top=2.25cm,bottom=2.5cm,left=2.5cm,right=2.5cm]{geometry}
\usepackage{graphicx}
\usepackage{amsmath,amssymb}
\usepackage{booktabs,array,longtable}
\usepackage{xcolor}
\usepackage[numbers,square,sort&compress]{natbib}
\usepackage{xurl}
\usepackage{hyperref}
\usepackage{caption}
\usepackage{float,placeins}
\usepackage{microtype}
\usepackage{titling}
\usepackage{tabularx}
\usepackage{array}
\newcolumntype{P}[1]{>{\raggedright\arraybackslash}p{#1}}
\newcolumntype{R}[1]{>{\raggedleft\arraybackslash}p{#1}}
\hypersetup{hidelinks,breaklinks=true}
\title{
  \huge\bfseries Vidi3: Toward Fine-grained Perception for Video Understanding and Creation}
\author{Intelligent Editing Team\thanks{A detailed contributor list can be found in Section~\ref{sec:contributor}.},
  Creation Intelligence, TikTok.\\
  \protect\url{https://bytedance.github.io/vidi-website/}}
\date{}
\begin{document}
\maketitle
\section*{Abstract}
\label{sec:abstract}
Recent frontier models can plan, use tools, and execute complex workflows, but their fine-grained spatio-temporal perception of video remains limited. We introduce Vidi3 for video understanding and creation, centered on video parsing (VP): converting raw video into structured audiovisual representations, including identity-consistent tracklets for person and non-person objects, shot boundaries and summaries, and speaker-attributed, time-aligned transcripts produced through diarization and automatic speech recognition. Together, these outputs describe who and what appears, where and when they appear, and who says what, providing reusable perceptual evidence for frontier agents. We introduce VUE-VP to evaluate the accuracy of tracklets, identity consistency, shot structure, and speaker-attributed transcription. Vidi3 outperforms Gemini 4 Argon and GPT-6 Astra across all five visual parsing metrics. For temporal retrieval (TR) and spatio-temporal grounding (STG) proposed in previous Vidi releases, Vidi3 achieves $54.19$ IoU AUC on VUE-TR-V2 and $46.23$ vIoU on VUE-STG, exceeding both frontier baselines and improving over the published Vidi2.5 results by $4.57$ and $7.59$ points, respectively. We further adapt Vidi3 to short-drama understanding through supervised fine-tuning and reinforcement learning for reasoning about characters, dialogue, and narrative events. We also integrate its perception capabilities into an agentic video-editing system, where a frontier agent coordinates Vidi3 and editing tools to complete complex user requests. These contributions connect fine-grained audiovisual perception, narrative reasoning, and tool use for video understanding and creation.

\begin{figure}[!htbp]
\centering
\includegraphics[width=\linewidth]{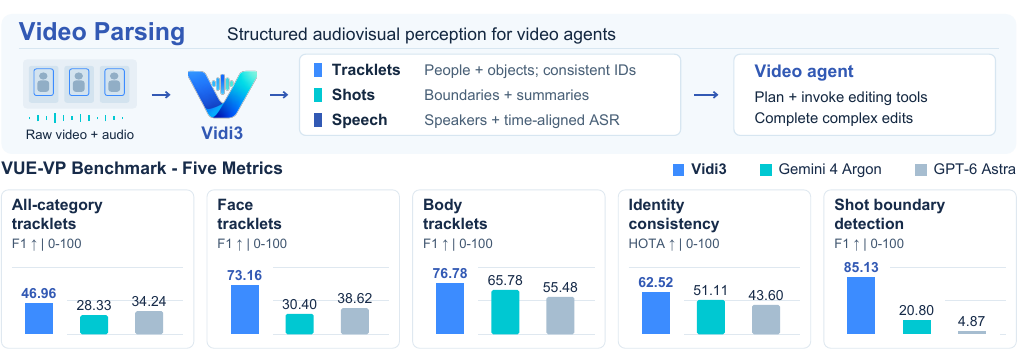}
\caption{Visual video parsing evaluation results on the proposed VUE-VP benchmark.}\label{fig:teaser}
\end{figure}

\section{Introduction}
\label{sec:introduction}
Video is a central medium for communication, learning, and entertainment, and a primary source material for content creation. 
From short dramas to professional editing, creation systems require understanding both the narrative and the precise appearances, actions, and speech within it. 
Recent frontier models such as GPT-6 Astra \citep{openai2026gpt6astra}, Gemini 4 Argon \citep{google2026gemini4argon}, and Claude Opus 5.5 \citep{anthropic2026opus55} have advanced reasoning, tool use, and the execution of multi-step workflows.
In video understanding, prior work has explored using language models to coordinate visual tools and iteratively gather relevant evidence \citep{DBLP:conf/eccv/WangZZY24}.
Together, these advances provide a foundation for agentic video creation.
However, translating high-level editing intentions into precise operations on source media requires fine-grained perception: an editing system must locate the intended content, distinguish recurring entities, and identify the temporal spans on which its tools should operate.

\begin{figure}[!bp]
\centering
\includegraphics[width=\linewidth]{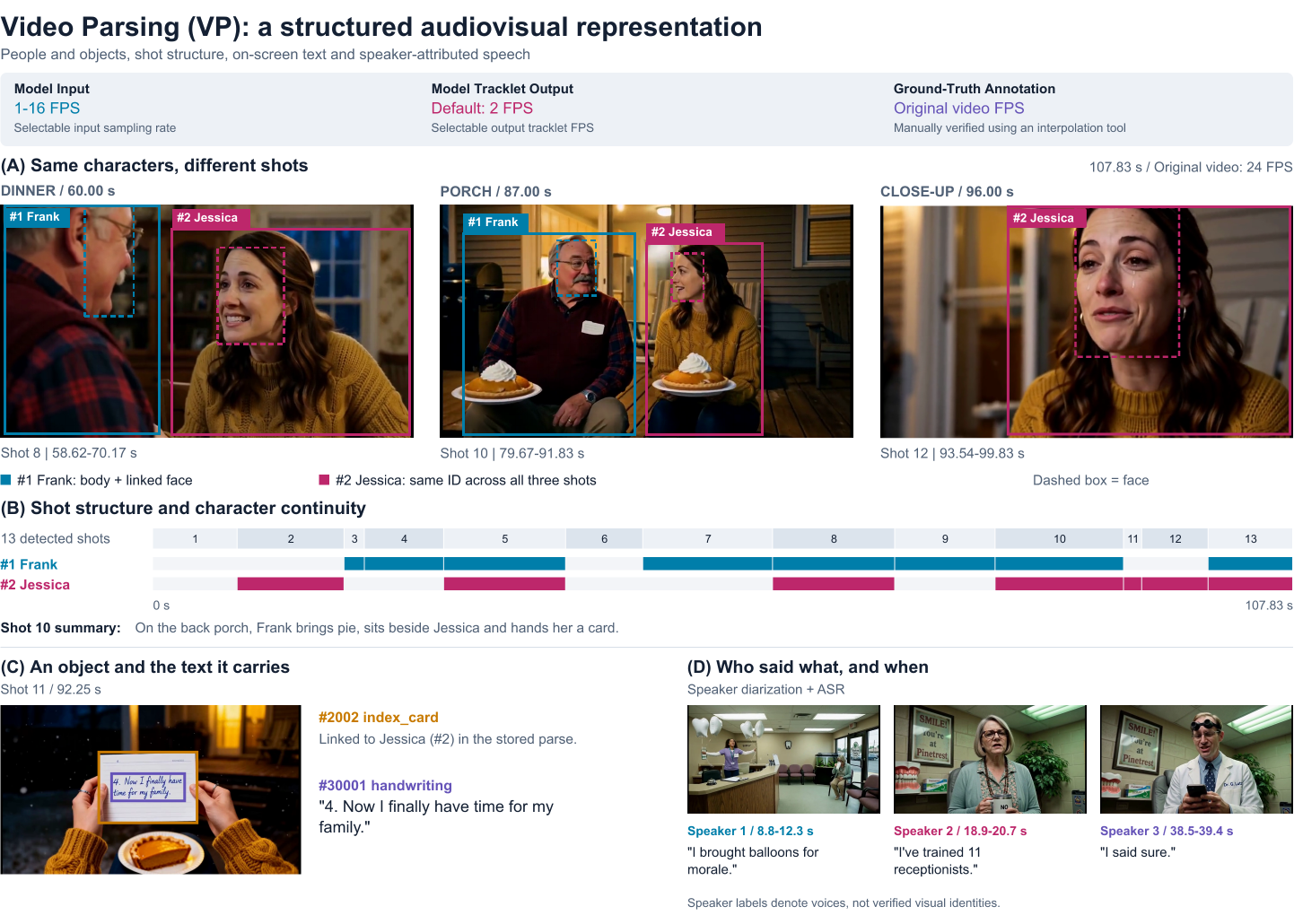}
\caption{Video Parsing (VP) produces a structured audiovisual representation. The source video of this figure is generated by video generative model for demonstration. The top strip shows model input ($1\sim16$ FPS), selectable output tracklet FPS (default: $2$ FPS), and ground-truth annotation at the original video FPS, manually verified using an interpolation tool. (A) Cross-shot character IDs and linked body/face boxes at $60$, $87$, and $96$ seconds, with selected non-person objects. (B) The $13$-shot structure and character-presence timelines, with a shortened shot summary; displayed shot numbers are one-based. (C) The card and its handwritten text at $92.25$ seconds. (D) Three speaker-labeled, time-aligned transcript excerpts. The qualitative examples pair video frames with selected model outputs. Both sample films are AI-generated at $24$ FPS; this source rate does not specify model sampling rates. Audio speaker labels are not verified visual identities.}\label{fig:video-parsing}
\end{figure}

Existing methods address complementary parts of this perception problem. ByteTrack \citep{zhang2022bytetrack} and MOTIP2 \citep{roussel2026motip2} improve trajectory association, while SAM 3 \citep{carion2025sam3} broadens concept-based detection and tracking. 
Video MLLMs such as SPARROW \citep{alansari2026sparrow} and TimeLens2 \citep{zhu2026timelens2} strengthen visual grounding and temporal localization, while STRAND \citep{nguyen2026strand} builds reusable object-centric trajectories. 
Shot-transition detectors such as TransNet V2 \cite{soucek2020transnetv2} identify boundaries between shots, providing temporal structure for navigating and segmenting edited video. 
On the audio side, large-scale speech recognition models such as Whisper \cite{DBLP:conf/icml/RadfordKXBMS23} recover spoken content, while audiovisual diarization benchmarks such as AVA-AVD \cite{DBLP:conf/mm/XuSTFYS22} study ``who is speaking'' and ``when is the person speaking'', including off-screen speakers. 
For video editing, these capabilities need to work together. Selecting a character's response requires locating the relevant person, identifying the intended utterance, and determining an appropriate temporal span.
A character may reappear after a shot change, and speech may continue while the camera shows someone else. The challenge therefore extends beyond solving individual perception tasks to organizing their outputs around explicit spatial, temporal, and identity references. 
Such a representation can provide reusable evidence for downstream systems, complementing the semantic summaries and answers produced by video captioning and question-answering models.

\begin{figure}[!bp]
\centering
\includegraphics[width=\linewidth]{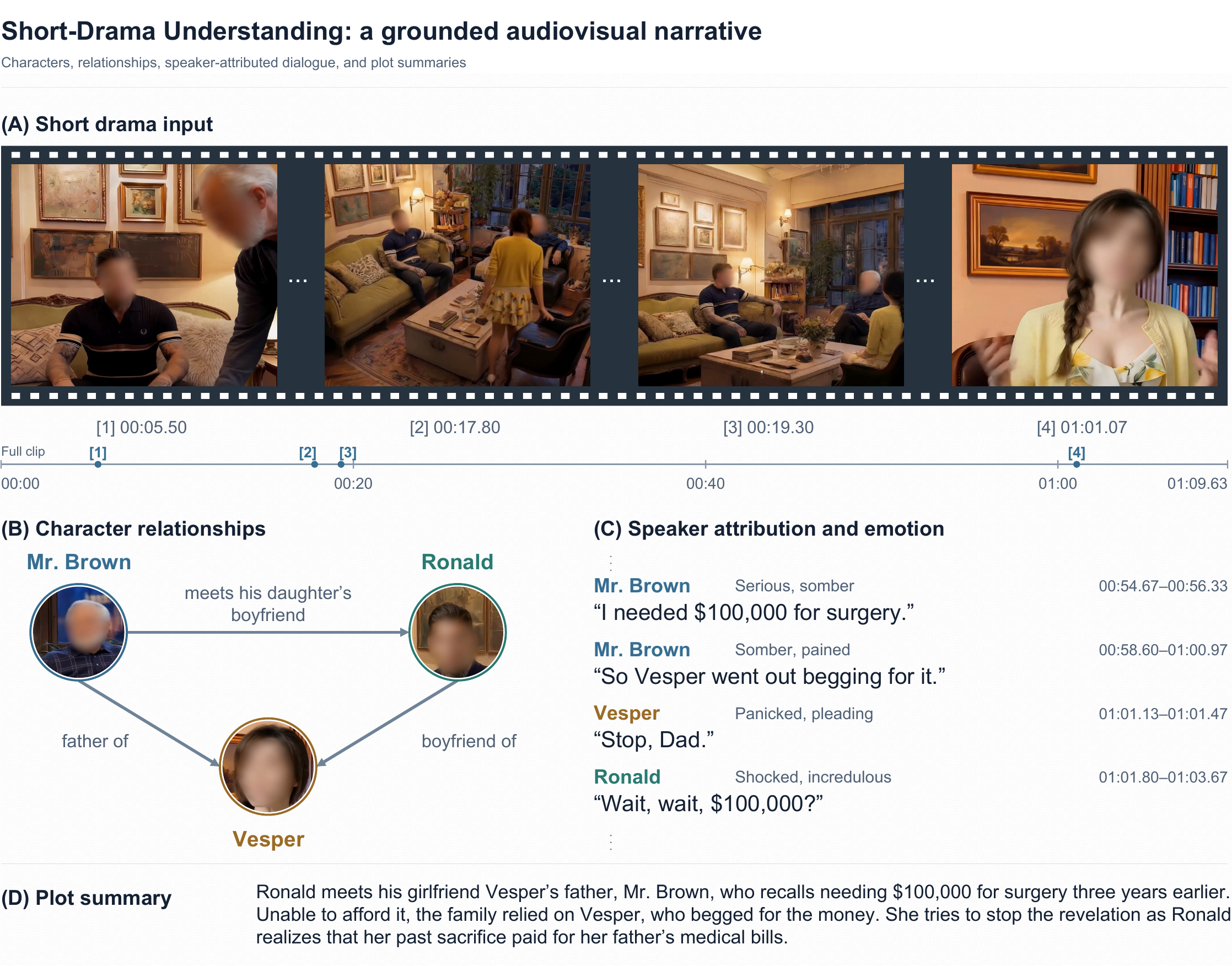}
\caption{Example of short-drama understanding. (A) Selected input frames and their positions within the clip. (B) Character relationships among Mr. Brown, Ronald, and Vesper. (C) Timestamped dialogue with speaker attribution and emotion labels. (D) A plot summary grounded in the characters' interactions and dialogue. These predictions support context-aware translation, expressive dubbing, and content remaking. Faces are blurred for privacy.}\label{fig:drama}
\end{figure}

In this report, we introduce Vidi3 along with the proposed \textbf{Video Parsing (VP)} task: converting raw video into a structured audiovisual representation of who and what appears, where and when they appear, and who says what. 
Figure~\ref{fig:video-parsing} illustrates this task through concrete examples. Frank (\#1) and Jessica (\#2) retain their identities across dinner and porch shots, and Jessica remains \#2 in close-up (Figure~\ref{fig:video-parsing}(A)).
Their body and face tracklets capture their locations over time and link each face to the corresponding person.
Beyond individual entities, shot boundaries organize the video into $13$ shots, with shot-level summaries describing what happens within each shot (Figure~\ref{fig:video-parsing}(B)).
The representation also captures finer visual content, including the card's handwritten text (Figure~\ref{fig:video-parsing}(C)).
VP further extends this account to speech: speaker diarization and automatic speech recognition distinguish speakers and produce time-aligned transcripts. 
For example,
``I brought balloons for morale'' is attributed to Speaker~1 at $8.8\sim12.3$ seconds (Figure~\ref{fig:video-parsing}(D)).
Together, these outputs organize entities, shot structure, text, and speech on a shared timeline, providing reusable perceptual evidence for video understanding and editing.

To assess these structured outputs, we introduce \textbf{VUE-VP}, complementing video question-answering and captioning benchmarks
\cite{DBLP:conf/cvpr/0002WH00LWX0L0024,DBLP:conf/cvpr/FuDLLRZWZSZCLLZ25,DBLP:conf/iclr/ChaiSDMMBHXM25}.
VUE-VP evaluates all-category, body, and face tracklets, person identity consistency, shot-boundary detection, and speaker-attributed transcription on their respective task splits. 
Vidi3 outperforms the evaluated GPT-6 Astra and Gemini 4 Argon baselines across all five visual metrics. 
These tasks test whether models recover explicit perceptual structure, rather than only producing the plausible descriptions or answers about the video.

\begin{figure}[!bp]
\centering
\includegraphics[width=\linewidth]{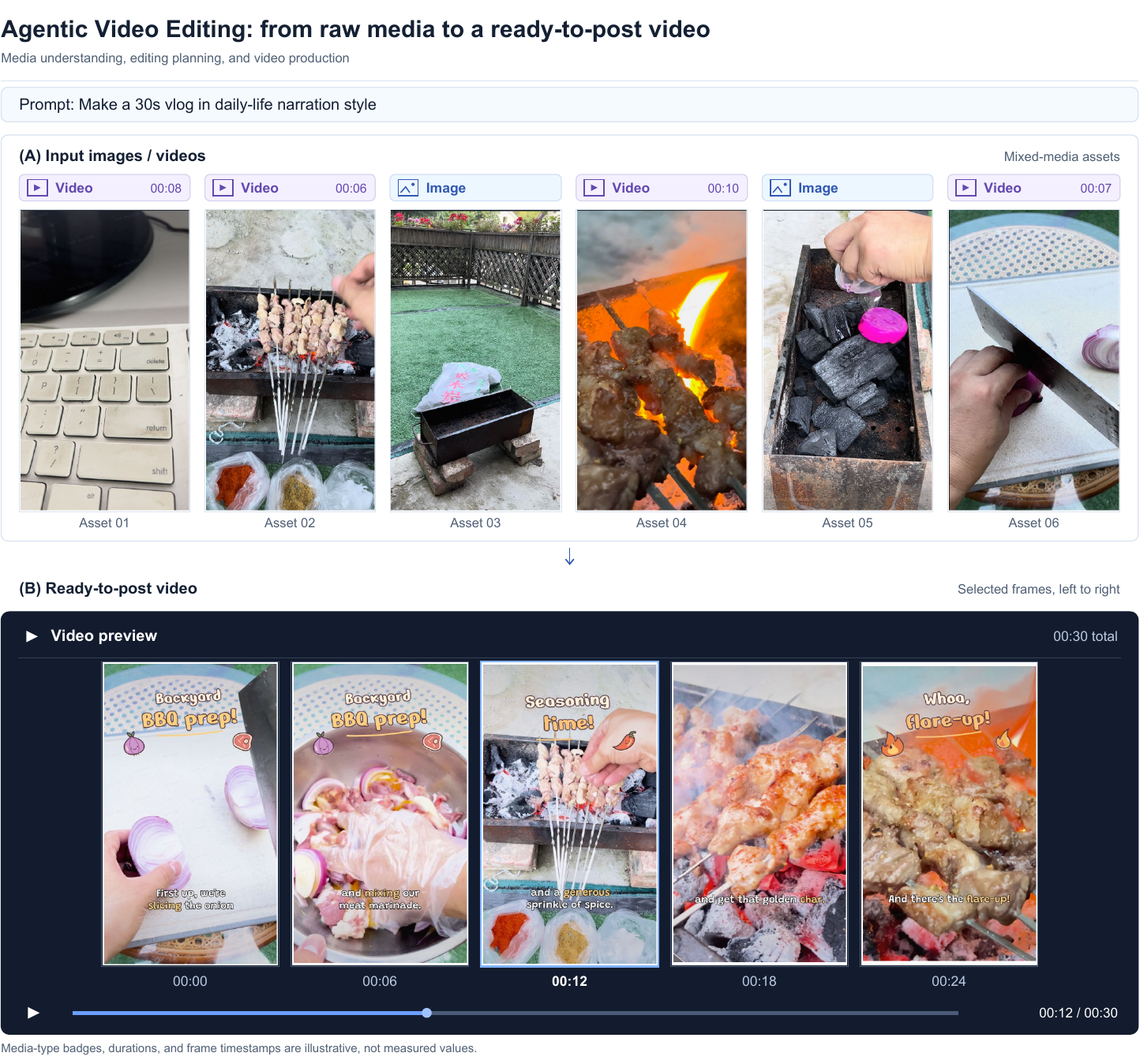}
\caption{Illustration of video editing task. Given raw multimedia contents along with requirement prompt, video editing task aims to produce a final video combined with an ordered video sequence, creative narrations, visual effects, sound effects, music, etc.}\label{fig:agentic}
\end{figure}

Vidi3 also retains and improves the Vidi series' language-conditioned
localization capabilities. 
Temporal retrieval (TR) identifies video spans relevant to a query, while spatio-temporal grounding (STG) localizes referred entities within those spans. 
Vidi3 achieves $54.19$ IoU AUC on VUE-TR-V2 and $46.23$ vIoU on VUE-STG, exceeding both frontier baselines and improving over the published Vidi2.5 results \cite{viditeam2025vidi25} by $4.57$ and $7.59$ points, respectively (Table~\ref{tab:localization}). 
These capabilities complement VP by allowing users and downstream systems to request specific content in addition to obtaining structured descriptions of the video.

Beyond parsing and localization, we explore two ways of connecting these capabilities to practical systems: domain-specific adaptation for narrative understanding and integration into a tool-using editing system.
The former develops richer interpretations of characters and events; the latter uses video understanding to guide operations on source media.

For \textbf{short-drama understanding}, we adapt Vidi3 through supervised fine-tuning and reinforcement learning to reason about characters, dialogue, and narrative events. Using audiovisual input, the model generates structured episode-level descriptions, character profiles and relationships, and timestamped, speaker-attributed dialogue with emotion labels. Figure~\ref{fig:drama} illustrates how these predictions connect recurring characters and their interactions across shots, grounding a coherent plot summary in the dialogue and visual context. The resulting narrative and character information supports downstream translation, dubbing, and content remaking, helping preserve plot coherence, character consistency, and emotional intent across languages and adaptations.

For \textbf{agentic video editing}, we established a script-to-video agent and post-trained a video editing planning model Vidi-Edit (Figure \ref{fig:agentic}). We constructed and curated in-house video-editing data to enhance the model's clip arrangement and creative writing abilities extended from general video understanding ability. In the inference stage, Vidi-Edit outputs a video editing plan given the raw multimedia contents and prompt. Instead of determining the final editing execution at once, our editing agent dynamically checks visual inputs and validates the editing status, enabling fine-grained editing refinement and effect generation for production-ready videos.

Looking ahead, we aim to develop Vidi3 toward a unified audiovisual foundation model, with atomic capabilities supporting fine-grained perception, narrative reasoning, and creation across domains. Future work will explore pretraining on broader audiovisual data, connecting visual identities and events with speakers and language, and scaling efficient processing to longer, higher-frame-rate videos. We also aim to strengthen transfer to new tasks and tool-using workflows. The long-term goal is to move beyond task-specific outputs toward reusable audiovisual representations that support both understanding and creation.
\section{Model Overview}
\label{sec:overview}
Vidi3 combines audiovisual modeling, data refinement, and task-specific post-training to support structured video parsing.
The architecture brings visual and audio representations into a language-model backbone, while configurable visual processing balances perceptual detail and computational cost.
An agent-driven research workflow improves the pipelines used to generate training data, and reinforcement learning further optimizes structured outputs against task-specific objectives.
This section outlines these components and their roles in supporting fine-grained perception and downstream reasoning.

\subsection{Architecture}
Vidi3 processes visual and audio inputs together with task instructions to
generate structured, task-conditioned outputs.
The model is built on vision-language backbones, including open-source models (Qwen3.5 \citep{qwen2026qwen35}, Gemma4 \citep{google2026gemma4}) or internal models, retaining their visual encoding components. Here we take the Qwen-based version as an example. We adopt the Audio Transformer (AuT) encoder from Qwen3-Omni \cite{xu2025qwen3omni} as audio tower. 
AuT processes log-Mel spectrograms through convolutional downsampling and Transformer layers with windowed self-attention. 
A two-layer MLP projector with a $4\times$ expanded hidden dimension aligns the resulting audio representations with the language model's embedding space. Input modalities and output formats vary according to the task.

High-frame-rate video introduces substantial visual redundancy, but fine-grained parsing also requires preserving local detail.
Prior work has explored visual-token reduction for efficient vision-language inference \cite{DBLP:conf/eccv/ChenZLBLZC24}.
We introduce Periodic High Details (PHD), which periodically allocates a larger token budget to selected frames while representing intermediate frames with fewer tokens.
We also provide configurable vision effort, allowing users to adjust the level of visual detail processed by the model.
For stable and efficient training, we adopt the Liger RMSNorm kernel \citep{hsu2024liger}, Apple's Cut Cross-Entropy (CCE) kernel \citep{wijmans2025cce}, and several custom GPU kernels to reduce memory overhead and improve hardware utilization.
Together, these mechanisms support different trade-offs between perceptual detail and computational cost.

To accommodate different temporal precision requirements, Vidi3 supports selectable input sampling rates from $1$ to $16$ FPS and configurable output tracklet rates. 
Tracklet input and output default to $2$ FPS, whereas shot-boundary detection defaults to $16$-FPS input and produces boundary timestamps. 
These model sampling and output rates are distinct from the annotation rate: ground-truth annotations are maintained at the video's original frame rate, with interpolated boxes manually verified using an annotation tool.

\subsection{Agent-Driven Data Pipeline Optimization}
Structured video parsing places demands on both individual labels and consistency across annotation components.
To obtain high-quality training data, we treat data pipelines as an additional target for improvement, using agent-driven research to investigate failure patterns from pre-defined metrics, formulate hypothesis to address the high-priority issues, experiment with public and internal models and tools, and evaluate the hypothesis to iterate the data pipeline.

\paragraph{Agent-Driven Research Workflow.}
Improving structured video parsing requires attention not only to model training but also to the pipelines that produce its supervision. We explore agent-driven research as a way to improve these pipelines through iterative experimentation.
Recent advances in reasoning, coding, and tool use have expanded the research workflows that AI agents can undertake. Karpathy's \emph{autoresearch} \citep{karpathy2026autoresearch} illustrates an autonomous loop in which an agent modifies code, executes experiments under a bounded budget, and retains changes according to evaluation feedback. Building on this general research paradigm, we equip agents with web search, GPU execution environments, and data-processing tools to improve established pipelines. Our objective is to improve the quality of generated data through iterative optimization against explicit metrics. Agents investigate failure patterns, identify relevant methods and models, implement candidate changes, and assess their effects through experiments.

To turn this objective into a concrete research process, we define each pipeline-improvement task by an initial implementation, development benchmarks, target metrics, and a resource budget.
Our development runs revealed two limitations of assigning the entire process to a single agent. First, agents occasionally skipped the required verification or reported task completion without sufficient supporting evidence. Second, extended implementation and debugging sequences sometimes displaced hypothesis generation and reconsideration of the research direction. These observations motivated separating research supervision, execution, and evaluation between multiple agents. Related work has also examined silent execution defects in automated ML research \citep{chen2026rankevolve} and the benefits of separating decisions about what to investigate from the execution of individual investigations \citep{samanta2026metareasoning}.

In summary, we organize the pipeline research workflow around three complementary roles. A \emph{Supervisor} maintains the research objectives, prioritizes hypotheses, and assigns bounded investigations. \emph{Developer agents} explore candidate approaches in parallel, implementing changes, executing experiments, and resolving technical issues. A separate \emph{Evaluator} inspects generated artifacts, execution records, and validation evidence, and assesses candidate performance using the prescribed evaluation protocol. The Supervisor reviews these findings to decide whether to retain a change, revise a hypothesis, or redirect the investigation. Completion claims are checked against the required outputs and verification evidence. This organization creates explicit review points while preserving attention to the broader research agenda. Candidate implementations, configurations, intermediate outputs, and evaluation records are retained to support reproducible comparisons and reuse across iterations.

\paragraph{Evaluation and Generalization.}
This iterative process also requires care in interpreting evaluation feedback: repeatedly testing candidate changes on the same benchmarks can lead to \emph{adaptive overfitting}.
That is, successive hypotheses and implementations can become increasingly tailored to the benchmarks providing feedback \citep{dwork2015holdout}. 
We therefore evaluate candidate changes across multiple development benchmarks and inspect their individual outcomes. Benchmark diversity helps expose improvements that depend on a particular setting and makes cross-benchmark regressions visible. However, repeatedly optimizing against a diverse benchmark suite can still produce specialization to that suite. Broader development coverage consequently provides a practical safeguard against narrow optimization, while generalization requires separate assessment on data excluded from the research loop.

\paragraph{Case Study and Scope.}
Applying this workflow to a representative data-processing pipeline, we obtained improvements over the initial manually designed implementation.
In a representative case study, agents proposed and tested hypotheses, located relevant models and methods, and implemented changes that improved an existing manually designed pipeline in more than 50 iterations. Across three development benchmarks, the selected configuration achieved $9.0\sim40.1\%$ relative reductions in the main error metric and $6.1\sim22.0\%$ relative reductions in another quality metric.

The improvements arose from both identifying suitable methods and refining processing logic and component interactions. These results demonstrate that agent-driven research can translate measurable data-quality objectives into concrete pipeline improvements. They establish gains over the initial pipeline on the evaluated development benchmarks; they do not isolate the contribution of multi-agent organization or establish generalization beyond those benchmarks.

\subsection{Reinforcement Learning and Reasoning}

\paragraph{Task-Specific Optimization and Transfer.}
Supervised fine-tuning establishes task behavior and structured output formats. 
Building on these checkpoints, we investigate reinforcement learning along two directions: improving fine-grained video understanding and extending reasoning capabilities through mixed-task training. 
We apply Group Relative Policy Optimization (GRPO) \cite{shao2024deepseekmath} with task-specific rewards, allowing different tasks to emphasize the aspects of output quality most relevant to their objectives.

For temporal retrieval, the reward is based on temporal intersection over union (tIoU), while spatio-temporal video grounding uses a joint spatio-temporal overlap reward.
Speaker-attributed transcription combines word error rate (WER) and concatenated minimum-permutation WER (cpWER) \cite{DBLP:journals/corr/abs-2307-11394}, with smaller multiplicative factors for temporal alignment and output validity. 
For open-ended VQA, an LLM judge \cite{DBLP:conf/nips/ZhengC00WZL0LXZ23} assigns a score from $0$ to $4$, which is normalized to $[0,1]$. A separate KL regularizer constrains deviation from the reference policy.
Together, these objectives target complementary capabilities: identifying relevant events, localizing entities across space and time, associating spoken content with speakers, and answering questions about video content.

Beyond performance on the directly optimized tasks, we examine transfer across video durations and related tasks, as well as the stability of long-form generation. 
In our evaluated settings, training on short videos can improve performance on longer videos, while reinforcement learning on spatio-temporal video grounding also benefits scene parsing.
We also observe reduced repetitive generation relative to the SFT model, including fewer repeated words and phrases in extended outputs. These observations suggest that task-specific optimization can benefit related aspects of video understanding and generation, although the extent of transfer depends on the training and evaluation setting.

\paragraph{Training-Rollout Consistency.}
Alongside reward design, stable optimization requires addressing discrepancies between rollout generation and training-time policy evaluation. 
Such discrepancies can arise from policy lag in asynchronous training and from differences between the execution engines. 
We first apply rollout correction by retaining token log-probabilities during rollout collection. 
Token-level truncated importance sampling then reweights policy-gradient contributions using the ratio between the pre-update actor probabilities and the recorded rollout probabilities, accounting for distribution mismatch between the two.

In addition to probability-based correction, we address numerical discrepancies between HF/FSDP training and vLLM rollout. 
We introduce invariant forward operators and training-side gradient adapters to align multimodal preprocessing, attention, projections, normalization, positional embeddings, MoE computation, and log-probability
evaluation across the two engines. 
Under validated configurations, independent actor replay verifies exact agreement at valid response positions for trajectories generated by the same policy version. 
These measures complement the task-specific objectives by improving consistency between the policy used to collect trajectories and its training-time evaluation.
\section{Video Parsing Benchmark}
\label{sec:benchmark}
Many widely used video-language benchmarks evaluate video question answering (VQA) \cite{DBLP:conf/cvpr/0002WH00LWX0L0024,DBLP:conf/cvpr/FuDLLRZWZSZCLLZ25} or captioning \cite{DBLP:conf/iclr/ChaiSDMMBHXM25, DBLP:conf/acl/ChenZRGLZSLZT25}. While these benchmarks assess increasingly detailed semantic and temporal understanding, they do not generally require models to output the explicit spatial coordinates, persistent entity identifiers, and speaker-linked timestamps needed for structured video parsing.
Instead, VUE-VP evaluates structured video parsing through spatial localization, persistent entity identities, speaker-attributed utterances, and editing boundaries. These capabilities are complementary: a semantically plausible answer or caption can still refer to the wrong person, attribute dialogue to the wrong speaker, or mislocalize a shot boundary. We evaluate them on their respective task splits, without assuming that every test video carries every annotation layer.

\begin{table}[!htbp]
\centering
\small
\caption{Comparison of benchmark scope and evaluation targets.}
\label{tab:benchmark-comparison}
\renewcommand{\arraystretch}{1.15}
\begin{tabularx}{\linewidth}{
  @{}
  >{\raggedright\arraybackslash}p{0.16\linewidth}
  >{\raggedright\arraybackslash}X
  >{\raggedright\arraybackslash}X
  >{\raggedright\arraybackslash}X
  @{}
}
\toprule
Benchmark & Spatial / identity structure
& Speech / editing structure & Evaluation targets \\
\midrule
MovieNet \cite{DBLP:conf/eccv/HuangXRWL20}
& Character boxes and identities on keyframes
& Subtitles, scene boundaries, shot-style tags
& Detection, identification, scene segmentation, and other tasks \\

TAO \cite{DBLP:conf/eccv/DaveKTSR20}
& Large-vocabulary object tracks with identities
& Not a scored target
& Object tracking; federated track mAP \\

AVA-AVD \cite{DBLP:conf/mm/XuSTFYS22}
& Face tracks and global speaker identities
& Who spoke when, including off-screen speakers
& Audiovisual diarization; diarization error rate \\

ClipShots \cite{DBLP:conf/accv/TangFKCZ18}
& Not a scored target
& Cuts and gradual-transition intervals
& Cut and gradual-transition detection \\

Video-MME \cite{DBLP:conf/cvpr/FuDLLRZWZSZCLLZ25}
& QA labels; no track output required
& Audio and subtitles as optional inputs
& Multiple-choice answer accuracy \\

\textbf{VUE-VP}
& Multi-entity tracks; face and attachment links
& Speaker-tagged transcripts; typed transitions
& Box F1; person HOTA; boundary F1; bounded cpWER \\
\bottomrule
\end{tabularx}
\end{table}

This structure can support downstream applications that require more than a semantic summary. For video editing, it provides explicit references for locating people, objects, dialogue, and transitions. For short-drama understanding, persistent identities and speaker attribution help connect characters and dialogue across shots. These representations may also serve as structured conditioning inputs for video generation \cite{DBLP:conf/acl/ChenZRGLZSLZT25}, although downstream application performance is not measured by the parsing benchmark itself.

\subsection{What VUE-VP Tests}\label{sec:benchmark-scope}
Recovering the structure needed for editing builds on several established lines of evaluation. MovieNet \cite{DBLP:conf/eccv/HuangXRWL20} already combines character identities with movie structure, while TAO \cite{DBLP:conf/eccv/DaveKTSR20}, AVA-AVD \cite{DBLP:conf/mm/XuSTFYS22}, and ClipShots \cite{DBLP:conf/accv/TangFKCZ18} examine tracking, speaker diarization, and shot transitions in depth. These structured outputs differ from the answer choices scored by Video-MME \cite{DBLP:conf/cvpr/FuDLLRZWZSZCLLZ25}, even when a question requires reasoning about the same people or events. As presented in Table~\ref{tab:benchmark-comparison}, the comparison makes this distinction explicit by separating the information a benchmark provides from the outputs its protocol actually evaluates.

\begin{figure}[!b]
\centering
\includegraphics[width=\linewidth,keepaspectratio]{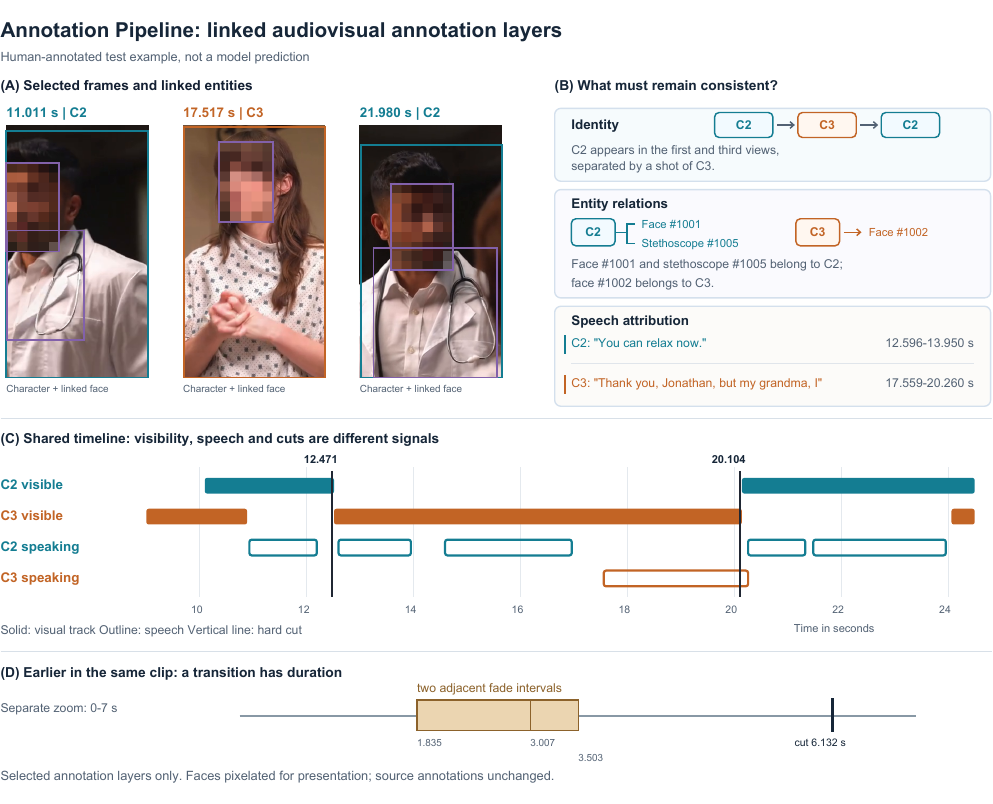}
\caption{\textbf{Linked annotation layers in a real test example.} C2 reappears after a view of C3, retaining the same identity and linked face. The shared timeline separates visual presence from speech: ``You can relax now'' is assigned to C2 at $12.596\sim13.950$ s while the view has switched to C3. Vertical lines mark hard cuts at $12.471$ and $20.104$ s. A separate earlier zoom shows two adjacent fade intervals, $1.835\sim3.007$ and $3.007\sim3.503$ s, and a hard cut at $6.132$ s. Colored boxes and timelines are selected annotations, not model predictions. Faces are pixelated only for presentation; source annotations are unchanged. This qualitative example does not establish the prevalence of these cases across the benchmark.}
\label{fig:linked-annotations}
\end{figure}

For an editing workflow, the next question is how these outputs fit together. Selecting a person's reply and its surrounding shots requires a stable reference to that person, the words assigned to them, and the relevant temporal boundaries. VUE-VP organizes these requirements around timestamped entities and explicit references. In Figure\nobreakspace{}\ref{fig:linked-annotations}, C2 retains the same identity before and after an intervening view of C3; linked face and attachment annotations identify which visible regions belong to C2. This distinguishes locating a region from preserving its relationship to an entity, within a schema that also covers objects, text, and background regions.

That persistent reference is also needed when visual presence and speech diverge. During the view of C3, the line ``You can relax now'' is still assigned to C2. A correct transcript alone would not establish this attribution, and assigning speech to the currently visible person would produce the wrong result. VUE-VP therefore records timed utterances with speaker identities that can refer to character tracks; speakers without an identified visual counterpart retain voice-only identities. The visual and speech layers can thus describe the same person without requiring them to be visible whenever they speak.

The same example shows why neither layer determines the editing structure. A cut changes the view without necessarily ending an utterance or changing its speaker, while a fade occupies an interval rather than a single instant. VUE-VP records these events by type and time so that, where the layers coexist, shot changes can be interpreted alongside entity tracks and speech instead of being treated as interchangeable segment boundaries. Figure\nobreakspace{}\ref{fig:linked-annotations} brings these relationships onto one timeline: identity persists across views, speech extends beyond visibility, and editing events describe how the views are joined.

VUE-VP's contribution is this edit-oriented organization and its accompanying parsing evaluation suite, rather than an unprecedented individual annotation type. The example illustrates how the layers connect, not universal joint coverage or measured editing success. Section\nobreakspace{}\ref{sec:dataset-quality} describes how the annotations are collected and reviewed; Section\nobreakspace{}\ref{sec:benchmark-metrics} specifies the separate localization, tracking, boundary, and attributed-transcription scores, including the relations they do not yet evaluate.

\subsection{Dataset and Annotation Quality}
\label{sec:dataset-quality}
The test materials include YouTube and short-drama clips, with task-specific annotations for entity tracks, speech, and transitions. Tracks cover characters, faces and other linked attachments, countable objects and groups, scene and overlay text, and background regions. Speech records timing, transcript, speaker identity, vocal delivery, and emotion. Transition annotations distinguish point events from intervals. Full label definitions are provided in Appendix\nobreakspace{}\ref{sec:annotation-appendix}, rather than enumerated in the main text.

Entity and speech annotation use two full-coverage rounds: annotators produce or correct the annotation, and reviewers inspect the result, accepting it unchanged or directly correcting errors. Spatial annotation is refined by replaying the video and stepping through intermediate frames, with ground truth tied to the original video clock. Programmatic checks verify geometry, timing, schema validity, and entity references; they supplement rather than replace human review. Shot-transition annotation uses Label, Checker, and final provider quality-assurance rounds, including correction, addition, and removal of events. Appendix\nobreakspace{}\ref{sec:annotation-appendix} retains the interfaces and detailed workflows.

\subsection{Evaluation Metrics}
\label{sec:benchmark-metrics}
We evaluate video parsing along four complementary dimensions: entity localization, identity-consistent tracking, shot-boundary detection, and speaker-attributed transcription.
We use established metrics with task-specific temporal alignment, eligibility rules, and aggregation, as detailed below.
Scores are computed separately for each video and then averaged with equal weight over eligible videos, rather than pooling detections, boundaries, or word counts across the dataset.

\paragraph{F1 of tracklets.}
We evaluate spatial localization using \textbf{All-category F1}, \textbf{Face F1}, and \textbf{Body F1}.
Specifically, all-category F1 pools boxes across all annotated categories and performs class-agnostic matching; Face F1 restricts the pool to face boxes, while Body F1 uses character-level boxes, corresponding to \texttt{character} entities in the annotation schema.
These metrics measure localization without using track identities or checking semantic-category agreement within each pool.

For each video and category pool, we retain the annotated ground-truth timestamps and add evaluation points in unannotated portions of the video using the frame period inferred from ground truth.
Prediction samples are aligned to this timeline by nearest-neighbor temporal matching.
The tolerance extends in both temporal directions and is the smaller of $250$ ms and half the estimated prediction sampling interval; it defaults to $250$ ms when that interval cannot be estimated.
At each evaluation point, we find a maximum-cardinality one-to-one matching between predicted and ground-truth boxes with IoU $\geq 0.5$.
Matched pairs count as true positives, and unmatched predicted and ground-truth boxes count as false positives and false negatives, respectively.
Counts are accumulated within each video before computing precision, recall, and their harmonic mean, F1.
Videos without ground-truth boxes in the evaluated pool are excluded, even if predictions are present, because they do not define a scoring clock.
For eligible videos, predictions aligned to evaluation points outside annotated intervals also contribute false positives.

\paragraph{HOTA.}
We evaluate person tracking using \textbf{Higher Order Tracking Accuracy (HOTA)} \citep{luiten2021hota}, which jointly measures detection accuracy (DetA) and identity association accuracy (AssA).
For each video, HOTA is computed as the square root of $\mathrm{DetA}\cdot\mathrm{AssA}$ at each IoU threshold and averaged over $19$ thresholds from $0.05$ to $0.95$ in increments of $0.05$. 
Predictions are aligned to ground-truth character timestamps using the same nearest-neighbor temporal tolerance described above, after which scoring is restricted to entities labeled as persons.
Unlike detection F1, HOTA does not add evaluation points in unannotated portions of the timeline.
Videos without a ground-truth character clock, or with neither ground-truth nor predicted person boxes after alignment, are excluded.
The reported score is the equal-weight mean of per-video HOTA, rather than a score computed from counts pooled across videos.

\paragraph{F1 of shot boundaries.}
We evaluate temporal segmentation through one-to-one matching of predicted and ground-truth boundaries.
A boundary timestamp is the midpoint between the preceding interval's end and the following interval's start.
Matching proceeds greedily in increasing order of absolute timestamp error.
The tolerance is determined by the ground-truth boundary type: the error must be strictly below $0.125$s for hard cuts or $0.2$s for soft transitions.
Soft ground-truth boundaries additionally require soft predictions, but agreement on the specific soft-transition subtype is not required.
For hard ground-truth boundaries, only the temporal criterion is applied.

Precision is the fraction of eligible predicted boundaries that are matched, while recall is the fraction of ground-truth boundaries that are matched.
Predictions strictly inside annotated montage intervals are excluded from precision matching and its denominator, but remain available for recall matching.
Precision and recall are therefore computed through separate matching passes.
We compute their harmonic mean within each video and report the per-video average.
Videos with neither ground-truth nor predicted boundaries receive F1 $=1$.
An explicitly empty prediction is scored as an empty boundary set; outputs that cannot be parsed cause evaluation to fail rather than being silently skipped or automatically assigned zero.
This metric evaluates boundary detection, not shot-summary quality.

\paragraph{Speaker-attributed transcription.}
We evaluate transcription using \textbf{concatenated minimum-permutation word error rate (cpWER)} and supplementary \textbf{word-only WER} \cite{DBLP:journals/corr/abs-2307-11394}.
Both use Whisper-based English text normalization.
Segments are ordered by start time when all segment timestamps are available; otherwise, their input order is retained, independently for reference and prediction.
For cpWER, utterances are concatenated within each speaker stream, and the one-to-one speaker assignment minimizing total word edit errors is selected, with empty streams accounting for unmatched speakers.
The error count is divided by the total number of normalized reference words in these speaker streams.

Word-only WER removes speaker attribution and evaluates the resulting transcript.
Before concatenation, synchronized segments with identical normalized text and identical start/end times on a $0.1$-second grid are counted once.
This deduplication applies to word-only WER, not cpWER, which retains words in their respective speaker streams.
Neither metric directly evaluates timestamp accuracy or correspondence between speaker labels and visual character identities.

Our reported text metrics use a bounded, per-video aggregation rather than corpus-level word weighting.
For either metric, let $E_v$ denote the per-video word error rate.
We report $E_{\mathrm{reported}}=\frac{100}{N}\sum_{v=1}^{N}\min(E_v,2).$
For a video with no normalized reference words, $E_v$ is defined as $0$ when there are no edit errors and $2$ otherwise.
Thus, clipping is applied before averaging, each video has equal weight, and reported scores lie in $[0,200]\%$, with lower values indicating better performance.
\section{Experiments}
\label{sec:experiment}
We evaluate Vidi3 from two complementary perspectives: recovering
structured audiovisual information through video parsing, and locating
query-relevant content through temporal retrieval (TR) and spatio-temporal
grounding (STG). We compare Vidi3 with GPT-6 Astra \citep{openai2026gpt6astra} and Gemini 4 Argon \citep{google2026gemini4argon}, and include the previous Vidi2.5 \citep{viditeam2025vidi25} on the temporal retrieval (VUE-TR-v2) and spatio-temporal grounding (VUE-STG) tasks.

\paragraph{Evaluation Settings.}
Vidi3 is evaluated without thinking mode. For tracklets, input and output rates are $2$ FPS, with temperature $1$, top-$p$ $0.95$, top-$k$ $64$, and a maximum of $50{,}000$ output tokens. 
Shot-boundary detection uses $16$-FPS input and predicts absolute timestamps, with a $16{,}384$-token limit. 
We use task-aligned prompts for the competing models, targeting $2$-FPS input for tracklets and $16$-FPS input for shot boundaries.
GPT-6 Astra uses uniformly sampled frames subject to a $120$-frame full-video cap, whereas Gemini 4 Argon accepts native video. 
These API constraints and task-specific decoding settings define the reported comparisons; they do not imply identical inference budgets.

\subsection{Video Parsing}
We evaluate Vidi3 on VUE-VP to assess how well it recovers entity-level structure, shot boundaries, and speaker-attributed speech on the corresponding task splits. 
The visual results in Table~\ref{tab:vp} cover all-category, face, and body tracklet F1, person HOTA, and shot-boundary F1. 
We first examine entity localization and tracking, then temporal segmentation, before turning to speaker-attributed transcription in Table~\ref{tab:speaker}. 
All metrics follow the definitions in Section~\ref{sec:benchmark-metrics}.

\paragraph{Entity Localization and Tracking.}
Table~\ref{tab:vp} reports all-category, face, and body tracklet F1,
person HOTA, and shot-boundary F1. 
Vidi3 outperforms both frontier baselines across all five visual metrics. 
It achieves $46.96$ all-category F1, exceeding the strongest competing result by $12.72$ points. 
Face and body F1 reach $73.16$ and $76.78$, with corresponding gains of $34.54$ and $11.00$ points over the best baselines.
Beyond localization, Vidi3 achieves $62.52$ person HOTA, compared with $51.11$ for Gemini 4 Argon and $43.60$ for GPT-6 Astra.
These results indicate improved entity localization and joint detection-association performance under the VUE-VP evaluation protocol.

\begin{table}[H]
\centering\small
\caption{Visual parsing on VUE-VP ($0\sim100$; higher is better). Best results are in bold.}\label{tab:vp}
\begin{tabular}{llrrr}
\toprule
\textbf{Task} & \textbf{Metric} & \textbf{Vidi3} & \textbf{GPT-6 Astra} \citep{openai2026gpt6astra} & \textbf{Gemini 4 Argon} \citep{google2026gemini4argon} \\
\midrule
All-category & F1 & \textbf{46.96} & 34.24 & 28.33 \\
Face & F1 & \textbf{73.16} & 38.62 & 30.40 \\
Body & F1 & \textbf{76.78} & 55.48 & 65.78 \\
Identity & HOTA & \textbf{62.52} & 43.60 & 51.11 \\
Shot boundaries & F1 & \textbf{85.13} & 4.87 & 20.80 \\
\bottomrule
\end{tabular}
\end{table}

\begin{figure}
    \centering
    \includegraphics[width=\linewidth]{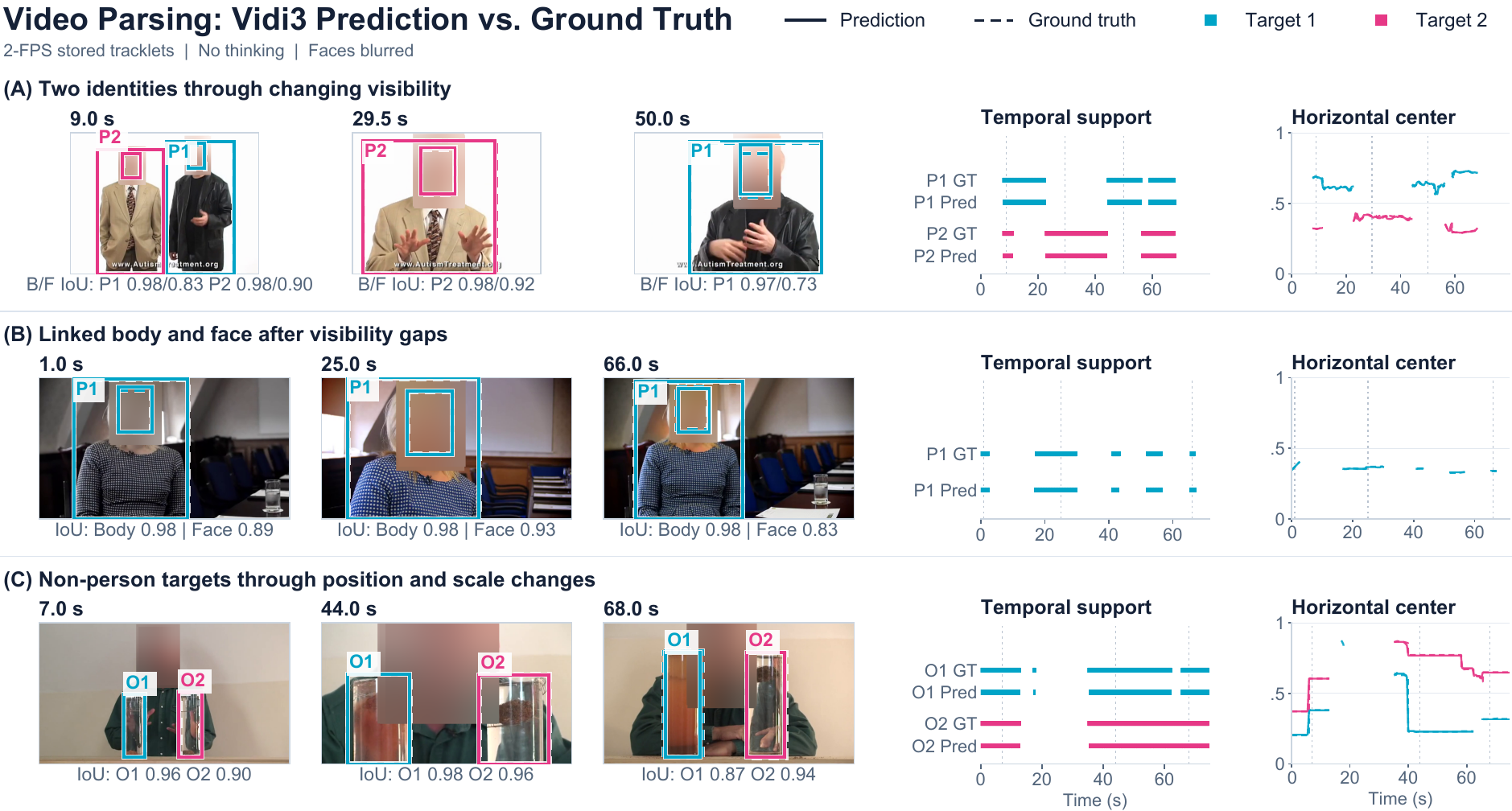}
    \caption{Qualitative results of Vidi3 on video parsing. All faces are blurred for privacy.}
    \label{fig:qualitative}
\end{figure}

The largest margin is observed in shot-boundary detection. Under the
reported evaluation settings, Vidi3 achieves $85.13$ F1, compared with
$20.80$ for Gemini 4 Argon and $4.87$ for GPT-6 Astra, a gain of
$64.33$ points over the strongest competing model. 
This task complements entity-level parsing by identifying the temporal structure of edited video. Precise boundaries are relevant to downstream editing operations, where inaccurate segment endpoints can truncate an action or spoken line. Qualitative results of Vidi3 are included in Figure \ref{fig:qualitative}.

\paragraph{Speaker-Attributed Transcription.}
Visual parsing alone does not capture who speaks when. We therefore evaluate the audiovisual component on VUE-VP Speaker EN using cpWER, as defined in Section~\ref{sec:benchmark-metrics}.
In Table~\ref{tab:speaker}, Vidi3 achieves $19.21\%$ cpWER; its word-only WER on the same split is $8.99\%$. 
The two metrics assess complementary aspects of the output, with cpWER additionally accounting for speaker attribution. 
Gemini 4 Argon obtains a lower cpWER of $8.25\%$, indicating that speaker-attributed transcription remains an area for improvement despite Vidi3's stronger visual parsing results.
The evaluated GPT-6 Astra endpoint does not support native audio input, so no transcription score is reported for that endpoint.

\begin{table}[H]
\centering\small
\caption{Speaker-attributed transcription on VUE-VP Speaker EN. cpWER is reported in percent; lower is better. A dash indicates that the evaluated GPT-6 Astra endpoint does not support native audio input.}\label{tab:speaker}
\begin{tabular}{lr}
\toprule
\textbf{Model} & \textbf{cpWER} $\downarrow$ \\
\midrule
GPT-6 Astra \citep{openai2026gpt6astra} & -- \\
Gemini 4 Argon \citep{google2026gemini4argon} & \textbf{8.25} \\
\midrule
Vidi3 & 19.21 \\
\bottomrule
\end{tabular}
\end{table}

\subsection{Temporal Retrieval and Spatio-Temporal Grounding}
While VP recovers structured information from a video, TR and STG identify content specified by a language query. 
TR predicts matching temporal intervals, and STG additionally localizes the referred entity with bounding boxes over time. These tasks complement parsing by supporting query-driven retrieval and footage selection.

\paragraph{Benchmarks and Metrics.}
We evaluate TR on the public VUE-TR-V2 using IoU AUC and STG on VUE-STG using video intersection over union (vIoU). 
Both metrics are reported on a $0\sim100$ scale. TR IoU AUC summarizes temporal overlap across thresholds and is distinct from mean tIoU. 
STG vIoU measures joint spatial and temporal overlap over complete tubes, rather than spatial overlap only within their temporal intersection.
Table~\ref{tab:localization} compares Vidi3 with the two frontier baselines and Vidi2.5. Vidi2.5 scores are previously published results
\cite{viditeam2025vidi25}, not new inference runs.

\begin{table}[H]
\centering\small
\caption{Temporal retrieval on VUE-TR-V2 and spatio-temporal grounding on VUE-STG. Higher is better for both metrics. Vidi2.5 results are the published benchmark scores \citep{viditeam2025vidi25}. Best results are in bold.}\label{tab:localization}
\begin{tabular}{lrr}
\toprule
\textbf{Model} & \textbf{TR (IoU AUC)} $\uparrow$ & \textbf{STG (vIoU)} $\uparrow$ \\
\midrule
GPT-6 Astra \citep{openai2026gpt6astra} & 37.30 & 8.11 \\
Gemini 4 Argon \citep{google2026gemini4argon} & 49.61 & 21.47 \\
Vidi2.5 \citep{viditeam2025vidi25} & 49.62 & 38.64 \\
\midrule
Vidi3 & \textbf{54.19} & \textbf{46.23} \\
\bottomrule
\end{tabular}
\end{table}

\paragraph{Localization Results.}
Vidi3 achieves the highest TR score of $54.19$ IoU AUC, improving over the published Vidi2.5 result by $4.57$ points. 
It also exceeds Gemini 4 Argon and GPT-6 Astra by $4.58$ and $16.89$ points, respectively. 
For STG, Vidi3 achieves $46.23$ vIoU, compared to $38.64$ for Vidi2.5, $21.47$ for Gemini 4 Argon, and $8.11$ for GPT-6 Astra. 
The corresponding gains are $7.59$, $24.76$, and $38.12$ points. 
Together, these results show that Vidi3 improves language-conditioned spatio-temporal perception while extending the Vidi series to the broader set of structured outputs evaluated by VUE-VP.
\section{Applications}
\label{sec:applications}
Building on the general video understanding and fine-grained audiovisual parsing introduced above, Vidi3 can be further post-trained for domain-specific reasoning or integrated into agentic systems to tackle more complex real-world tasks. 
We explore these two paths through post-training for short-drama understanding and integration into an agentic video editing workflow.

\subsection{Short Drama Understanding}
Short-drama understanding requires linking dialogue to the correct characters and following the narrative across shots, providing essential context for downstream translation and dubbing.
This task draws on long-video understanding \citep{DBLP:conf/cvpr/DoorenbosSG26}, movie narration that connects visual evidence with unfolding plots \citep{DBLP:conf/acl/YueZWJ25}, and audiovisual diarization that associates speech with speakers, including those off screen \citep{DBLP:conf/mm/XuSTFYS22}.
Recent work on short-drama generation further motivates structured understanding of characters and narratives for video creation \citep{DBLP:journals/corr/abs-2609-00646,DBLP:journals/corr/abs-2605-22144}.
In short dramas, these challenges arise together: characters recur across rapidly changing shots, dialogue often continues across cuts, and the visible person is not necessarily the one speaking.
Reliable understanding therefore requires tracking character identities across shots while linking each utterance to its speaker.

We adapt Vidi3 to produce structured episode-level descriptions, character profiles and relationships, and speaker-attributed subtitles. 
These outputs provide character and narrative context for downstream translation, dubbing, and content remaking, helping preserve plot coherence, character consistency, and emotional intent across languages and adaptations.

\paragraph{Post-training.} 
To improve character and speaker consistency, we first perform supervised fine-tuning (SFT) on short-drama data, followed by reinforcement learning targeting these capabilities.
In subsequent SFT experiments, we expand the training corpus to approximately one million videos with dubbing across multiple languages.
Alongside this expansion, we refine the training data to address malformed outputs, inconsistencies between subtitle text and timestamps, and incorrect speaker assignments.
We further incorporate human-corrected examples and increase the proportion of long videos to target failure cases observed in production.
These data-focused iterations complement post-training objective design by addressing annotation quality and coverage of challenging scenarios.

\paragraph{Effect of reinforcement learning.} 
We assess speaker attribution using two complementary metrics: pairwise consistency and speaker-cluster temporal intersection over union (tIoU).
Pairwise consistency evaluates whether pairs of subtitle segments are correctly assigned to the same speaker or to different speakers.
Speaker-cluster tIoU measures temporal agreement between the predicted and reference speaker groups, complementing the pairwise assessment with a group-level measure of temporal coverage.
For semantic outputs that are less amenable to rule-based scoring, such as character names and plot descriptions, we additionally use an LLM-as-a-judge \citep{DBLP:conf/nips/ZhengC00WZL0LXZ23}.
On the test benchmark with human-verified speaker annotations, Vidi3 trained with GRPO \citep{shao2024deepseekmath} improves the evaluated metrics relative to its SFT initialization.

\paragraph{Production impact.}
We deploy Vidi3 in an internal production workflow for short-drama understanding, replacing a previous pipeline based on a proprietary model.
In this deployment, Vidi3 reduces the cost of the video-understanding stage by approximately $98.8\%$ relative to the previous pipeline, while maintaining comparable performance on the deployed tasks.

\subsection{Agentic Video Editing}
\begin{figure}[H]
\centering
\includegraphics[width=\linewidth,height=0.55\textheight,keepaspectratio]{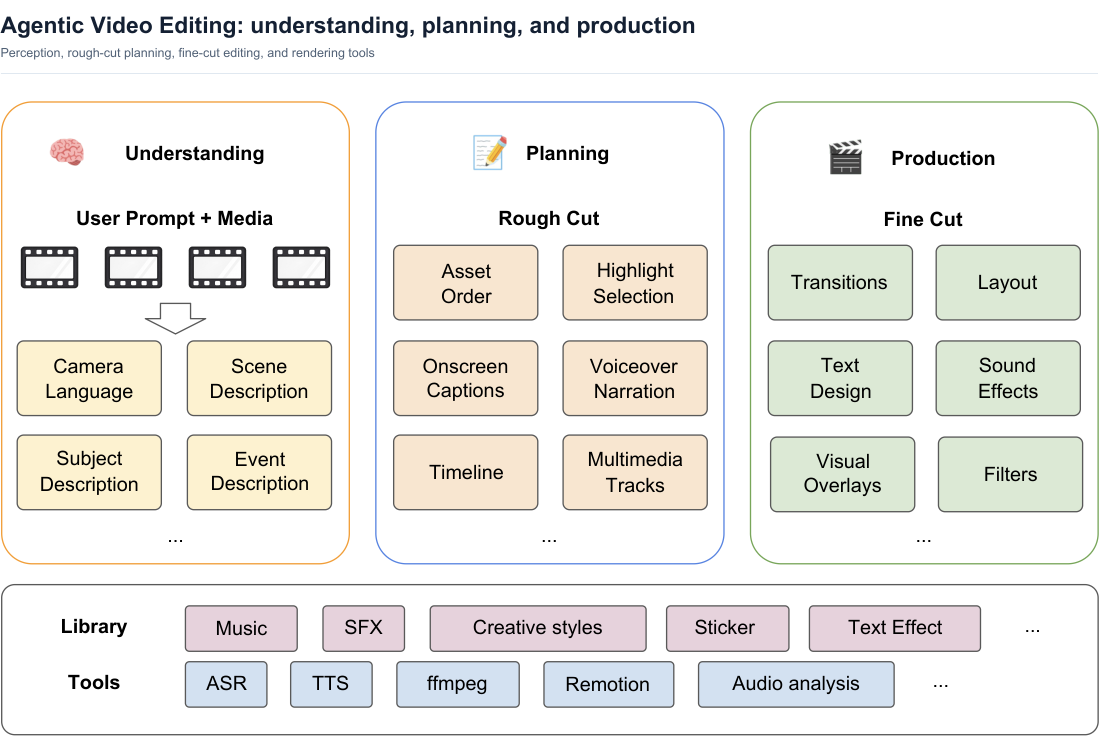}
\caption{Video editing capabilities and functionalities. The agent adaptively understands the user media, plans the rough-cut storyboard along with narrations, and produces the final video with pre-made effects.}\label{fig:editing-capabilities}
\end{figure}

Video editing \cite{DBLP:journals/corr/abs-2412-09513,DBLP:conf/emnlp/0005LWSSXZCLX025,DBLP:conf/cvpr/ZhouQLCJ26} turns source media into an ordered sequence of shots, accompanied by narration, captions, visual effects, and sound. 
It requires both semantic planning and precise operations on the source material: deciding what to include is inseparable from locating the relevant content and choosing where each segment begins and ends. 
Fine-grained video understanding provides the evidence needed for these decisions, while planning and editing tools turn them into coherent output. 
As shown in Figure~\ref{fig:editing-capabilities}, we extend the workflow-based Vidi-Edit system into an agentic video editing framework, with further post-training on video editing planning data.
Within this framework, Vidi3 provides fine-grained audiovisual perception, the adapted Vidi-Edit planning component proposes clip arrangements, captions, and voiceover content, and a frontier-model agent orchestrates these capabilities and editing tools through iterative execution and revision.

\paragraph{Post-training for editing planning} Our targeted video editing planning mainly focuses on clip arrangement and on-screen captions/voiceover creation, which are the core creative content in editing. 
We constructed $7.8$ million in-house video editing data for SFT, including but not limited to pure-text data, image-text paired data, video-text paired data, and multi-round interleaved multimodal data. 
Based on the in-house data, we further constructed $800$K CoT data for SFT and curated $2$K data for RL to enhance the reasoning ability of model, where the rewards consider temporal relations and causal relations between assets to ensure their correct logical order.

\begin{figure}[H]
\centering
\includegraphics[width=\linewidth]{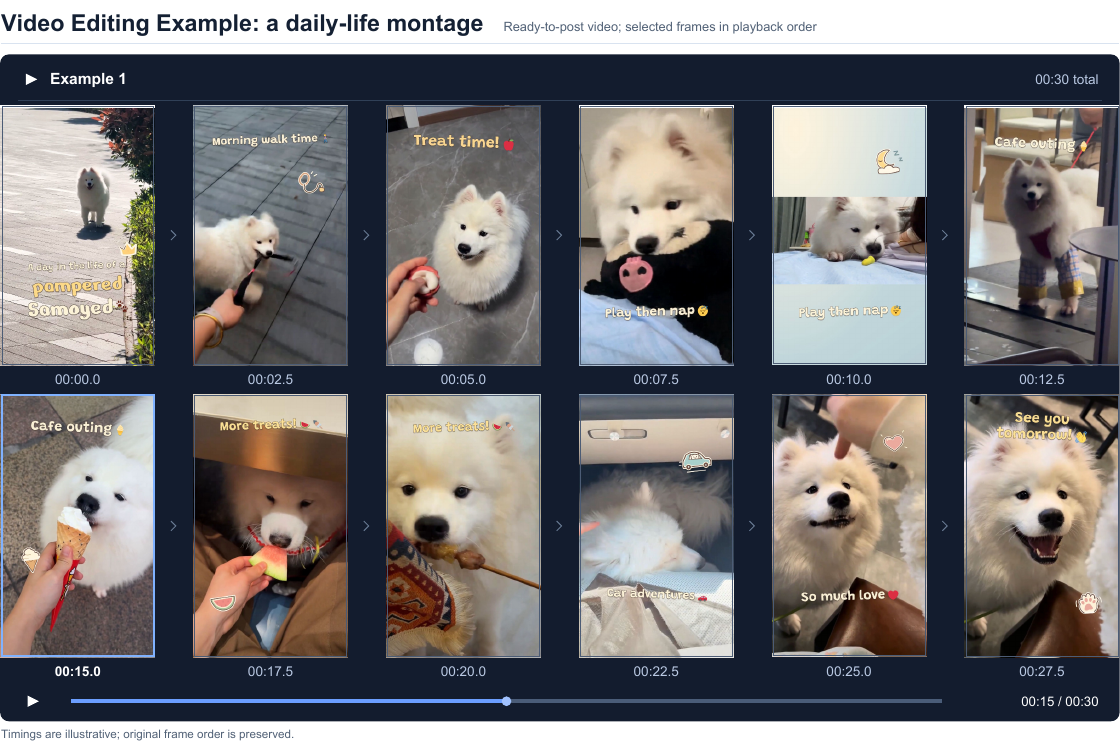}
\includegraphics[width=\linewidth]{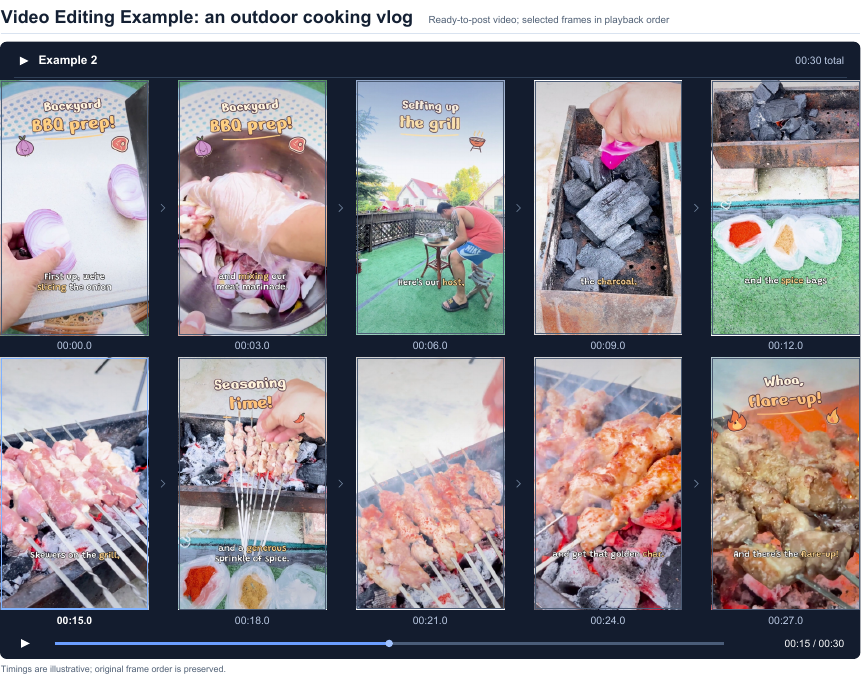}
\caption{Example of produced video. Video frames are ordered from left to right, top to bottom.}\label{fig:editing-example-one}
\end{figure}

\paragraph{Agentic framework} 
Prior work has explored interleaving reasoning with tool use \cite{DBLP:conf/iclr/YaoZYDSN023} and coordinating visual tools for iterative video understanding \cite{DBLP:conf/eccv/WangZZY24}.
Building on our previous workflow-based Vidi-Edit system, we develop an agentic editing framework organized around asset understanding, storyboard planning, and video production.
The agent accesses editing skills and an asset library, and invokes tools such as ffmpeg, Remotion, and other customized components. 
Rather than committing to a complete execution plan at the outset, it inspects source media and intermediate rendered outputs, then uses these observations to guide subsequent editing actions and revisions.
Figure~\ref{fig:editing-example-one} illustrates two example output videos.

% \begin{figure}[H]
% \centering

% \caption{Example of produced video. Video clips are ordered from left to right, top to bottom.}\label{fig:editing-example-two}
% \end{figure}
% \FloatBarrier
\section{Conclusion}
\label{sec:conclusion}
We introduced Vidi3, extending the Vidi series from language-conditioned retrieval and grounding toward structured audiovisual parsing. 
Vidi3 produces entity tracklets with persistent identities, shot boundaries and summaries, and speaker-attributed, time-aligned transcripts. 
These outputs provide explicit spatial, temporal, and identity references that complement semantic descriptions of video content, supporting both video understanding and creation.

We also introduced VUE-VP to evaluate key dimensions of video parsing. Vidi3 outperforms the evaluated frontier baselines across all five visual metrics and improves temporal retrieval and spatio-temporal grounding over the published Vidi2.5 results.
Beyond these benchmarks, we explored domain-specific adaptation for short-drama understanding and integration into an agentic video editing workflow. 
These applications illustrate how structured perceptual outputs can provide context for narrative reasoning and evidence for tool-mediated editing decisions.

Reliable cross-shot identity association, precise temporal localization, and consistent alignment between visual identities and speakers remain important challenges. 
Future work will extend evaluation to longer and more diverse narratives, improve the balance between perceptual detail and computational efficiency, and investigate how perceptual uncertainty can inform downstream planning and verification. 
Our broader goal is to make structured audiovisual perception a reusable
foundation for reasoning and acting on video.
\clearpage
\section{Contributors}
\label{sec:contributor}
\textbf{Core Contributors - Research - Foundation (alphabetical order)}\\
Dawei Du, Fan Chen, Fangyi Chen, Guang Chen, Jiankang Wang, Jin Liu, Sijie Zhu, Xiao Lin, Xin Gu, Yexiang Liu, Yicheng He, Yuan-Hong Liao, Zhenfang Chen. \\

\noindent\textbf{Core Contributors - Research - Application (alphabetical order)}\\
Feng Gao, Lexin Tang, Lu Xu, Shaobo Fang, Shu Zhang, Yaojie Shen, Ye Yuan, Yiming Cui, Yulei Niu. \\

\noindent\textbf{Core Contributors - Infrastructure  (alphabetical order)}\\
Haojun Zhao, Iris Xu, Kuan Lu, Peng Chen, Ruinan Ma, Ruiqi Yang, Yankai Chen. \\

\noindent\textbf{Team Leads}\\
Longyin Wen\textsuperscript{*}, Xiaohui Shen.\\

\noindent\textbf{Contributors (alphabetical order)}\\
Duoyun Zhou, Essen Hu, Ethan Yu, Hexin Bai, Joseph Lu, Ke An, Liquan Pei, Lu Guo, Lusha Li, Neng Li, Shelly Zhu, Xintong Liu, Yajin Zhang, Yijie Huang, Yunfei Lu, Yuxing Wei, Yuxuan Xia.\\

\begingroup
\renewcommand{\thefootnote}{\fnsymbol{footnote}}
\footnotetext[1]{Corresponding author.}
\endgroup
\renewcommand{\thefootnote}{\arabic{footnote}}
\clearpage

\appendix
\setcounter{figure}{0}
\setcounter{table}{0}
\renewcommand{\thefigure}{\thesection.\arabic{figure}}
\renewcommand{\thetable}{\thesection.\arabic{table}}
% Generated from Lark revision 659; rebuild with python convert.py.
\section{Annotation Schema and Interfaces}\label{sec:annotation-appendix}

This appendix retains the full annotation vocabulary and interface details supporting the compact benchmark description in Section\nobreakspace{}\ref{sec:benchmark}.

\subsection{Annotation Vocabulary and Scope}
\label{sec:annotation-schemas}
The annotation layers describe video at complementary levels. Tracklets identify visible entities and their locations over time; speech labels connect utterances with timing and speaker; and shot-boundary labels capture edits and transitions. Each layer has its own annotation unit and schema, and together they provide a structured account of video content and editing.

\subsubsection{Tracklets: Annotation Scope}
Tracklets connect frame-level boxes to persistent entities. Each track records where an entity appears and preserves its identity as it moves, becomes occluded, or reappears. As shown in Table~\ref{tab:track-schema}, annotations cover characters, attachments, countable things, text, and background regions; for characters, inclusion follows the visibility and box-size thresholds defined in the rules. These tracks also provide visual references used by speech annotations.

\begingroup\small
\setlength{\tabcolsep}{5pt}
\renewcommand{\arraystretch}{1.2}
\begin{longtable}{@{}P{0.22\dimexpr\linewidth-4\tabcolsep\relax}P{0.39\dimexpr\linewidth-4\tabcolsep\relax}P{0.39\dimexpr\linewidth-4\tabcolsep\relax}@{}}
\caption{Visual track categories and their definitions.}\label{tab:track-schema}\\
\toprule
\textbf{Field} & \textbf{Values} & \textbf{Definition} \\
\midrule\endfirsthead
\multicolumn{3}{@{}l}{\footnotesize\itshape\tablename~\thetable{} (continued)}\\
\toprule
\textbf{Field} & \textbf{Values} & \textbf{Definition} \\
\midrule\endhead
\midrule\multicolumn{3}{r@{}}{\footnotesize\itshape Continued on next page}\\\endfoot
\bottomrule\endlastfoot
Track type & \path{character}; \path{attachment}; \path{thing}; \path{thing_group}; \path{background}; \path{text} & Character: people or personified entities. Attachment: independently visible item linked to a character. Thing: independently countable object. Thing group: dense adjacent instances grouped together. Background: continuous environmental region. Text: visible words in the frame. \\
\addlinespace[4pt]
Character category & \path{person}; \path{cartoon_character}; \path{3d_character}; \path{animal_character}; \path{robot_character}; \path{puppet_character}; \path{other_character}; \path{crowd} & Real human; 2D animated character; 3D-rendered character; personified animal; personified robot or AI; puppet or doll character; other personified entity; dense indistinguishable crowd. \\
\addlinespace[4pt]
Text category & \path{scene_text}; \path{overlay_text} & Text physically present in the filmed scene, such as a sign; text composited over the image, such as subtitles or a watermark. \\
\addlinespace[4pt]
Attachment category & \path{face}; examples include hat, glasses, phone, bag, umbrella, watch, wheelchair, cane, and tools & Face has dedicated box and identity rules. Other attachments are visible items worn, held, or associated with a character and are linked to the parent character track. \\
\addlinespace[4pt]
Thing category & Open-set English names, for example \path{cup}, \path{car}, \path{book} & Name the largest complete countable object; use singular for one instance and group labels for dense adjacent instances. \\
\addlinespace[4pt]
Background category & Natural: \path{sky}, \path{cloud}, \path{grass}, \path{tree_canopy}, \path{water}, \path{mountain}, \path{sand}, \path{snow}, \path{field}, \path{river}, \path{sea}, \path{flower_field}, \path{fallen_leaves}. Built: \path{wall}, \path{floor}, \path{ceiling}, \path{road}, \path{sidewalk}, \path{building_facade}, \path{fence}, \path{carpet}, \path{staircase}, \path{bridge}, \path{parking_lot}. Fallback: \path{other_bkg} & Closed vocabulary for uncountable continuous regions; use the fallback only when no listed background category applies. \\
\end{longtable}
\endgroup
\subsubsection{Speech and Speakers}
Speech annotations pair each timed utterance with a transcript, a persistent speaker identity, voice tags, and emotion tags. An identifiable on-screen speaker links to a character track; a single voice without a matching track receives a numbered \path{voice-only} identity, while several people speaking together are represented as a numbered \path{crowd}. Voice describes how a sound is delivered or produced, not who speaks, and multiple voice tags can be combined. Emotions are assigned to each utterance and may also be multi-label.

\begingroup\small
\setlength{\tabcolsep}{5pt}
\renewcommand{\arraystretch}{1.2}
\begin{longtable}{@{}P{0.22\dimexpr\linewidth-4\tabcolsep\relax}P{0.39\dimexpr\linewidth-4\tabcolsep\relax}P{0.39\dimexpr\linewidth-4\tabcolsep\relax}@{}}
\caption{Speech fields, speaker references, and vocal labels.}\label{tab:speech-schema}\\
\toprule
\textbf{Field} & \textbf{Values} & \textbf{Definition} \\
\midrule\endfirsthead
\multicolumn{3}{@{}l}{\footnotesize\itshape\tablename~\thetable{} (continued)}\\
\toprule
\textbf{Field} & \textbf{Values} & \textbf{Definition} \\
\midrule\endhead
\midrule\multicolumn{3}{r@{}}{\footnotesize\itshape Continued on next page}\\\endfoot
\bottomrule\endlastfoot
Speaker identity & \path{character #N}; \path{voice-only N}; \path{crowd N} & \path{character #N} links to a character track; \path{voice-only N} identifies one speaker with no matching track; \path{crowd N} represents multiple people speaking or singing together. Numbering keeps each identity consistent. \\
\addlinespace[4pt]
Utterance content & \path{start_ms}; \path{end_ms}; \path{text} & The utterance start and end times in milliseconds, together with the transcribed words. \\
\addlinespace[4pt]
Voice tags & Delivery: \path{normal}; \path{singing}; \path{whisper}; \path{inner_monologue}; \path{non_human}\newline{} Source: \path{voiceover}; \path{background_music}; \path{phone}; \path{device_playback}\newline{} Effects: \path{reverb}; \path{distorted} & Select all applicable tags across the delivery, source, and effects axes; more than one voice tag may apply to an utterance. \\
\addlinespace[4pt]
Emotion tags & \path{sadness}; \path{anger}; \path{happiness}; \path{surprise}; \path{fear}; \path{disgust}; \path{calm}; \path{nervousness}; \path{embarrassment}; \path{sarcasm}; \path{grievance}; \path{excitement} & One or more emotions or tones conveyed by the vocal delivery; judge the voice, not just the literal wording. \\
\end{longtable}
\endgroup
\subsubsection{Shot Boundaries}
Shot-boundary labels describe how a video is divided by edits. They record hard cuts, gradual transitions, and interval-level editing events, using a timestamp for an instantaneous cut and a start-end interval when an event has duration. This distinction represents both where a shot changes and how the change occurs. Alongside tracks and speech, boundary labels capture the structure of the video as edited.

\begingroup\small
\setlength{\tabcolsep}{5pt}
\renewcommand{\arraystretch}{1.2}
\begin{longtable}{@{}P{0.22\dimexpr\linewidth-4\tabcolsep\relax}P{0.39\dimexpr\linewidth-4\tabcolsep\relax}P{0.39\dimexpr\linewidth-4\tabcolsep\relax}@{}}
\caption{Shot-transition categories, subtypes, and timing rules. These tolerances specify annotation requirements, not the prediction-matching tolerances used for evaluation in Section~\ref{sec:benchmark-metrics}.}\label{tab:shot-schema}\\
\toprule
\textbf{Field} & \textbf{Values} & \textbf{Definition} \\
\midrule\endfirsthead
\multicolumn{3}{@{}l}{\footnotesize\itshape\tablename~\thetable{} (continued)}\\
\toprule
\textbf{Field} & \textbf{Values} & \textbf{Definition} \\
\midrule\endhead
\midrule\multicolumn{3}{r@{}}{\footnotesize\itshape Continued on next page}\\\endfoot
\bottomrule\endlastfoot
Event category & \path{hard}; \path{soft}; \path{segment} & Instantaneous cut; gradual or effect-based transition; interval-level shot or editing event. \\
\addlinespace[4pt]
Hard subtypes & \path{standard}; \path{hard_cut_match}; \path{jump_cut}; \path{textual_cut} & Ordinary instantaneous shot change; cut preserving a visual, semantic, or audio match; same-camera temporal discontinuity; static or minimally dynamic cut with a significant on-screen text change. \\
\addlinespace[4pt]
Soft subtypes & \path{dissolve}; \path{fade}; \path{wipe}; \path{digital}; \path{invisible_transition} & Blending of two shots; fade from or to a solid frame; incoming shot progressively replaces outgoing shot; synthesized effect such as blur, zoom, morph, or glitch; cut concealed by masking or motion such as a whip pan. \\
\addlinespace[4pt]
Segment subtypes & \path{montage}; \path{longtake}; \path{freeze_frame}; \path{speed_ramp}; \path{split_screen}; \path{interstitial} & Aggregated rapid-cut sequence; continuous complex shot longer than 15 seconds; held still frame; playback-speed change within a shot; simultaneous panels or viewpoints; non-narrative insert such as a title card or logo. \\
\addlinespace[4pt]
Other labels & \path{other}; Not Applicable & \path{other} means a transition exists but is not in the subtype list. Not Applicable means no transition is present. \\
\addlinespace[4pt]
Timing and review & Timestamp or start-end interval; Label, Checker, BPO QA & Hard cuts are frame-exact (0 ms tolerance); soft-transition boundaries may use 200 ms when inherently ambiguous. Segment boundaries follow the actual transition at each end. Reviewers accept or correct proposals, add missed events, and remove false detections. \\
\end{longtable}
\endgroup

\subsection{Annotation Interfaces and Detailed Workflows}
\label{sec:annotation-workflows}

We use task-specific workflows for entity-centric annotation and shot-transition review (Figure\nobreakspace{}\ref{fig:annotation-workflows}). Entity-centric annotation combines spatial localization, persistent identities, and speaker-aligned speech in the VPT workspace. Shot-transition annotation uses separate Label, Checker, and business process outsourcing (BPO) quality assurance (QA) rounds to review candidate boundaries and transition intervals. BPO QA denotes the final quality-assurance review by the outsourced annotation provider.

\subsubsection{Entity-Centric Interface and Annotation Sequence}
\label{entity-centric-interface-and-annotation-sequence}

Figure\nobreakspace{}\ref{fig:annotation-workflows}(A) shows the VPT annotator with the \texttt{Tracks} view open. The video canvas displays entity boxes, while the track list records identities, temporal segments, and attachment-to-character links. The example includes a character, a separately localized face linked to that character, and scene objects such as the exercise mat. Faces are pixelated in all displayed frames for presentation without changing the source annotations. The synchronized timeline and frame-stepping controls support inspection and refinement between keyframes. The \texttt{Speech} and \texttt{Guide} tabs provide access to utterance annotation and instructions. The optional attribute module in the current interface is outside the benchmark scope reported here.

Figure\nobreakspace{}\ref{fig:annotation-workflows}(C) summarizes the entity-centric workflow into five stages: review video, localize, refine tracks, annotate speech, and validate and export. Annotators first scan the video for shot changes and select keyframes. Localization covers characters, including human, cartoon, and 3D characters; visible faces and other attachments linked to their parent characters; countable objects and object groups; readable scene and overlay text; and background regions. Faces are annotated separately from character boxes, and readable text is boxed one line at a time. Annotators then step through intermediate frames and replay the video to refine boxes and correct drift, retaining the same identity when a tracked entity reappears across shots. The sampled frames in Figure\nobreakspace{}\ref{fig:annotation-workflows}(C) illustrate identity continuity as pose and apparent scale change within a shot, rather than the full range of entity categories. The feedback loop represents repeated playback and localization correction.

Speech annotation records each utterance's transcript, start and end times, identifiable speaker, voice label, and emotion. Figure\nobreakspace{}\ref{fig:annotation-workflows}(C) presents two complete utterances linked to Character \#1, both annotated with normal voice and calm emotion. Speaker identity is maintained independently of whether the speaker is visible in a particular frame. After spatial and speech annotation, track-level QA, schema validation, and reference checks precede export.

\subsubsection{Shot-Transition Review Rounds}
\label{shot-transition-review-rounds}

\begin{figure}[htp]
\centering
\includegraphics[width=\linewidth]{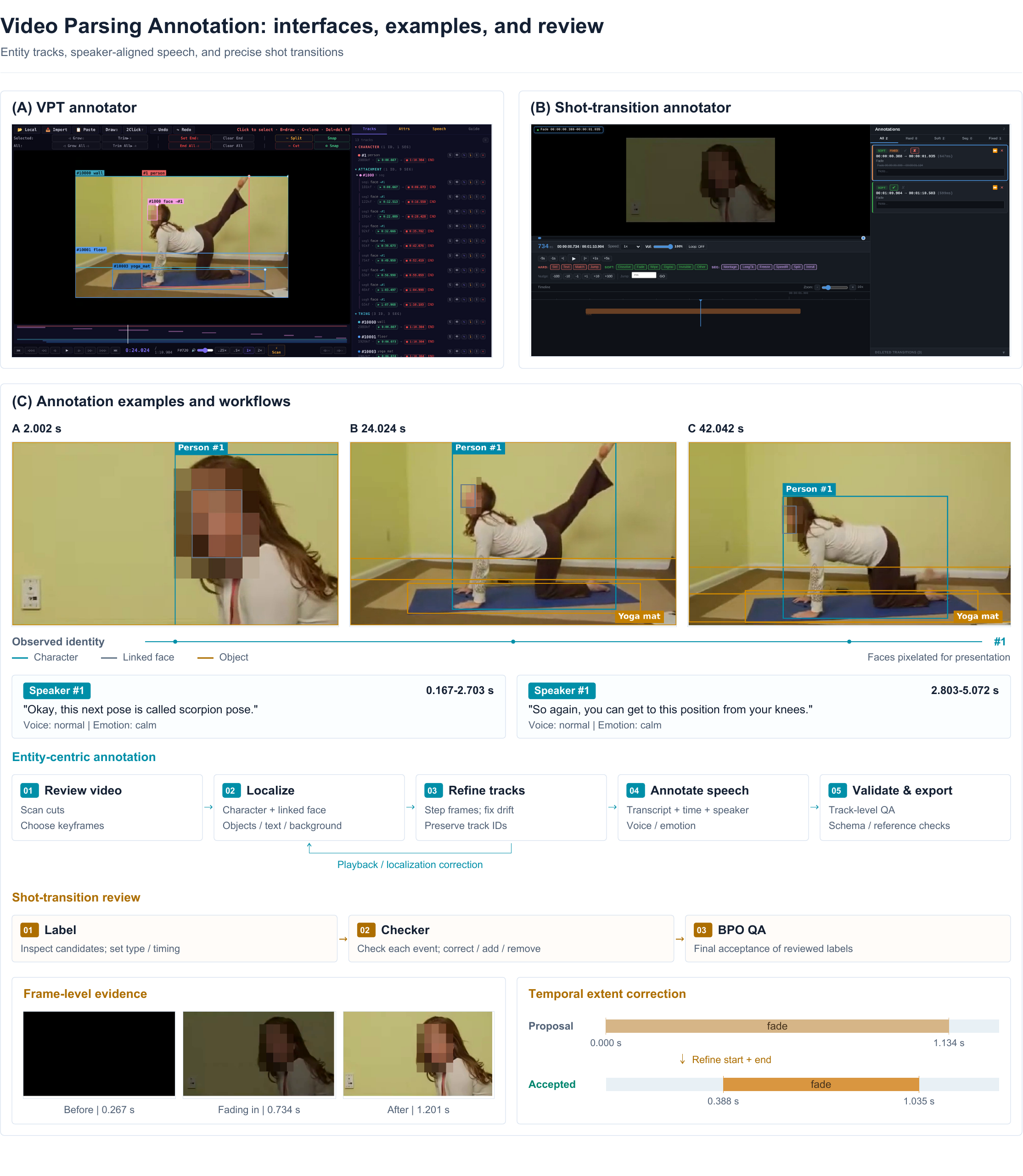}
\caption{Annotation interfaces and workflows. (A) The VPT annotator displays entity boxes, face-to-character links, track segments, and a synchronized timeline. (B) The shot-transition annotator displays a reviewed fade interval and its original temporal extent. Nonessential interface controls are omitted. (C) Three sampled frames retain all annotated entity boxes, including the face linked to Character \#1, with representative descriptive labels. Two speech examples show transcripts, timing, speaker identity, voice, and emotion. The fade comparison uses a shared time scale. Faces are pixelated throughout the figure for presentation; the source annotations are unchanged. BPO QA denotes business process outsourcing quality assurance, the final review by the outsourced annotation provider.}\label{fig:annotation-workflows}
\end{figure}

Figure\nobreakspace{}\ref{fig:annotation-workflows}(B) shows the shot-transition annotator with a reviewed event selected. The event list displays transition types, timestamps or intervals, and correction history. Frame stepping, loop playback, and fine temporal adjustment support inspection around each boundary; the timeline shows the selected interval in context. Reviewers can retain or correct a candidate, add a missed event, and remove a false detection.

Shot-transition annotation follows the three review rounds summarized in Figure\nobreakspace{}\ref{fig:annotation-workflows}(C). During Label, annotators inspect candidate events, retain correct proposals, and adjust transition type or timing when needed. During Checker, every event is reviewed, with further corrections, additions, or removals as necessary. BPO QA provides final acceptance of the reviewed labels.

Review considers both transition type and temporal extent. A hard cut is localized at a boundary timestamp, whereas a gradual transition requires an interval. The selected event in Figure\nobreakspace{}\ref{fig:annotation-workflows}(B) illustrates temporal refinement: the proposed fade interval of $0.000\sim1.134$ s is revised to $0.388\sim1.035$ s, retaining the fade label while correcting its start and end. Figure\nobreakspace{}\ref{fig:annotation-workflows}(C) presents frames before, during, and after the fade-in and compares the proposed and accepted intervals on the same time scale. This example illustrates the reviewed outcome rather than attributing the correction to a specific review round.

\FloatBarrier

\clearpage
% Retain the source draft's full background bibliography, including uncited works.
\bibliographystyle{unsrtnat}
\bibliography{main}
\end{document}